\documentclass[letterpaper]{article} 
\usepackage{aaai2027}  
\usepackage[hyphens]{url}  
\usepackage{graphicx} 
\usepackage{natbib}  
\usepackage{caption} 
\usepackage{algorithm}
\usepackage{algorithmic}

\usepackage{newfloat}
\usepackage{listings}
\DeclareCaptionStyle{ruled}{labelfont=normalfont,labelsep=colon,strut=off} 
\floatstyle{ruled}
\newfloat{listing}{tb}{lst}{}
\floatname{listing}{Listing}

\usepackage{booktabs}

\usepackage{pifont}
\usepackage{multirow}
\newcommand{\best}[1]{\textbf{#1}}
\usepackage{amsmath}
\usepackage{amssymb}
\usepackage{pdfpages}

\title{Demand-Aware Mixed Resolution Diffusion for Scene Text Image Restoration}
\author{
    Hanxing Chi\textsuperscript{\rm 1},
    Zhenyao Wu\textsuperscript{\rm 1}\corresponding,
    Xinyi Wu\textsuperscript{\rm 1},
    Yu Wang\textsuperscript{\rm 1},
    Song Wang\textsuperscript{\rm 1, \rm 2}\corresponding,
    Congchao Zhu\textsuperscript{\rm 1}
}

\affiliations{
    \textsuperscript{\rm 1}Honor Device Co., Ltd. \\
    \textsuperscript{\rm 2}Shenzhen University of Advanced Technology\\
    \{chihanxing, wuzhenyao, wuxinyi, wangyu24, zhucongchao\}@honor.com\\
    wangsong@suat-sz.edu.cn
}

\begin{document}

\maketitle

\begin{abstract}
Scene Text Image Restoration (STIR) requires faithful background recovery and accurate reconstruction of fine-grained character structures. Text and background exhibit substantially different restoration demands, yet existing diffusion models allocate latent tokens uniformly across the image, limiting representation capacity for structurally complex character regions.
To address this issue, we propose Demand-aware Mixed Resolution Diffusion (DMRD), which reallocates latent token density according to spatial restoration demands. DMRD incorporates Overlap-aware Mixed-resolution Attention (OMA) for consistent interaction across heterogeneous token densities and a Coupled Dual-resolution Decoder (CDD) to progressively unify heterogeneous latent representations before image reconstruction, enabling efficient high-fidelity restoration without uniformly increasing token density. Experiments on RealCE, UZ-ST, and WeEdit demonstrate state-of-the-art restoration performance with competitive computational efficiency.
\end{abstract}

\section{Introduction}
Scene Text Image Restoration (STIR) aims to simultaneously restore degraded background content and reconstruct intact fine-grained character structures from low-quality scene images, serving as a critical preprocessing step for autonomous navigation~\cite{zhang2020street} and scene text understanding~\cite{luan2026textcot}. Recent diffusion models~\cite{lin2025harnessing,fang2026one}, particularly Diffusion Transformer (DiT), have demonstrated remarkable restoration capability by leveraging generative priors and high-capacity visual representations. However, they still struggle to reconstruct fine-grained character structures in small text regions. We argue that an important reason lies in the limited latent token density of current DiT architectures. Since each latent token represents a local image region, higher token density naturally provides greater local representation capacity, which is critical for modeling structurally complex text patterns. This limitation is particularly critical for STIR, where even subtle errors in character strokes or layouts may alter character identity and directly lead to Optical Character Recognition (OCR) failures.
\begin{figure}[!t]
    \centering
    \includegraphics[width=\linewidth]{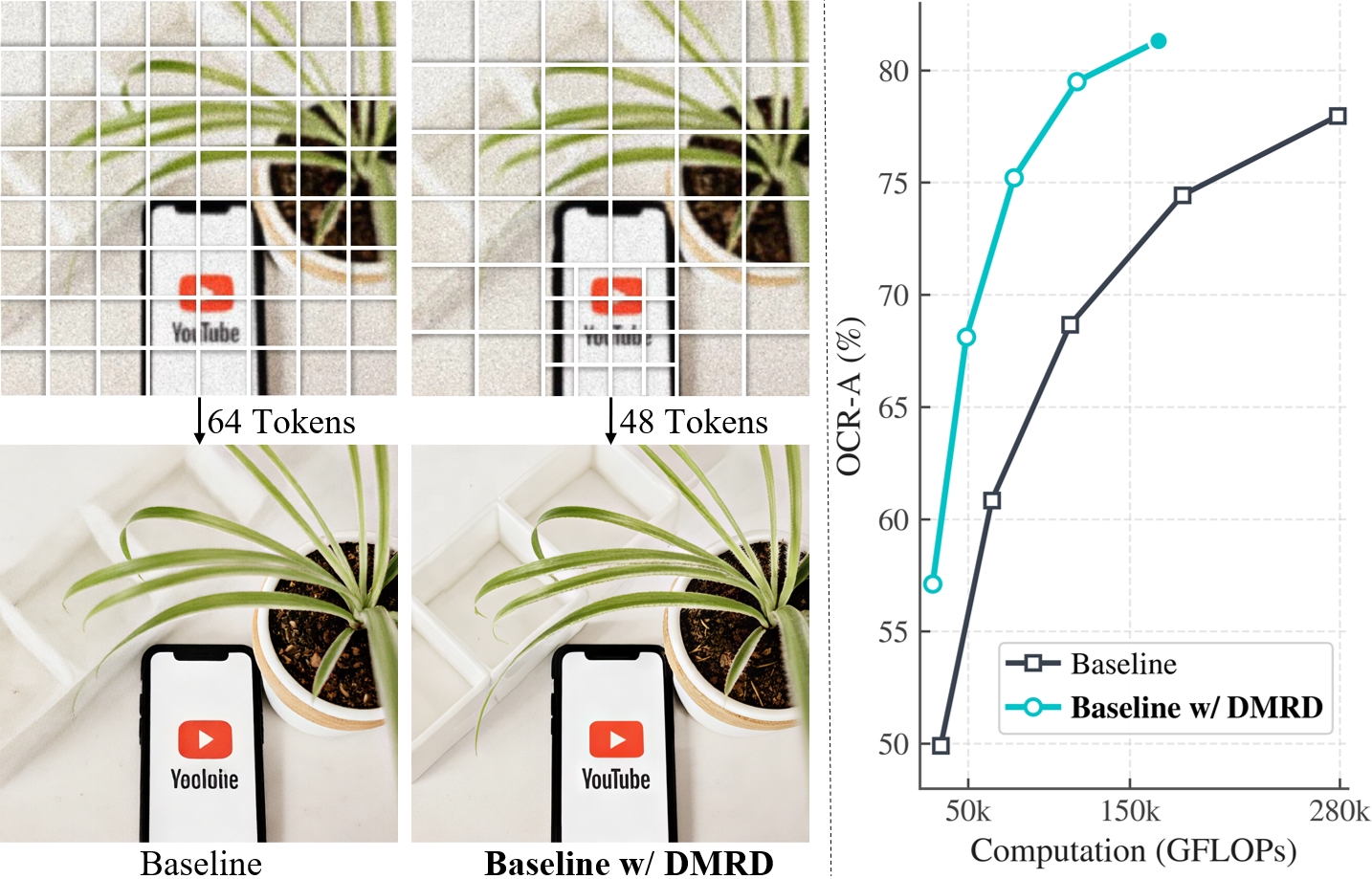}
    \caption{
    DMRD enables efficient and high-quality reconstruction with fewer tokens. By reallocating DiT tokens, DMRD maintains reconstruction fidelity and achieves better text restoration than the baseline (Left). The accuracy-computation curve further demonstrates its superior efficiency, obtaining higher OCR Accuracy (OCR-A) with reduced computational cost (Right).
    }
    \label{fig:motivation}
\end{figure}

A straightforward solution is to increase the restoration resolution and thereby provide more latent tokens. However, the quadratic computational complexity of DiT makes such an approach prohibitively expensive. More importantly, increasing the resolution uniformly ignores the highly heterogeneous nature of scene text restoration. Text regions contain concentrated semantic information and require precise reconstruction, while less critical regions usually tolerate moderate distortions without affecting scene understanding. 
This observation raises an important question: \textbf{Can representational capacity be dynamically allocated according to spatial restoration demands under a fixed computational budget?}

Recent mixed-resolution diffusion models~\cite{wu2026phasealignedropemixedresolutiondiffusion,chao2026foveateddiffusionefficientspatially} provide a promising direction by assigning different token densities to different regions for adaptive computation allocation. However, applying them to low-level restoration is non-trivial, as pixel-level fidelity makes inconsistencies at token-density boundaries—the spatial interfaces between regions sampled at different token densities—directly visible after decoding. Effective cross-resolution interaction and feature fusion are therefore essential.

Motivated by this observation, we propose a Demand-aware Mixed-resolution Diffusion (DMRD), which allocates representational capacity according to spatial restoration demands, assigning high-density tokens to text regions and low-density tokens to less critical background regions, as shown in Fig.~\ref{fig:motivation}. 
To enable seamless interaction between heterogeneous token densities, we introduce an Overlap-aware Mixed-resolution Attention (OMA) mechanism that facilitates consistent information exchange across different token densities. We further develop a Coupled Dual-resolution Decoder (CDD) that progressively unifies heterogeneous latent features before image reconstruction, producing a coherent restored image from mixed-resolution representations.

Experiments on RealCE~\cite{ma2023benchmark}, UZ-ST~\cite{luo2026restore}, and WeEdit~\cite{zhang2026weedit} demonstrate that our framework achieves superior OCR Accuracy and restoration image quality with the same or even less computational cost. Furthermore, our approach can be integrated into existing DiT-based restoration frameworks, showing its potential as a general strategy for demand-aware image restoration.
Our contributions are summarized as follows:
\begin{itemize}
    \item We observe that STIR exhibits spatially heterogeneous reconstruction requirements, where text regions typically demand higher representation capacity.
    \item We extend mixed-resolution diffusion from image synthesis to low-level restoration by developing the OMA and the CDD, addressing boundary inconsistency and capacity mismatch introduced by heterogeneous token representations.
    \item DMRD is compatible with existing DiT-based restoration models and provides an effective approach for improving restoration efficiency and fidelity.
\end{itemize}

\section{Related Work}
\subsection{Diffusion-based Image Super-resolution}
Real-world Image Super-resolution (Real-ISR) has achieved significant advances with the emergence of diffusion models~\cite{rombach2022high,esser2024scaling,labs2025flux1kontextflowmatching}. Early methods mainly leverage pretrained UNet-based diffusion models by incorporating degradation-aware conditioning~\cite{lin2024diffbir,wang2024exploiting,wu2024seesr}, semantic guidance~\cite{yu2024scaling,lin2025harnessing,yang2024pixel}, or one-step distillation strategies~\cite{wu2024one} to improve restoration quality. More recently, DiT-based diffusion models have emerged as a promising architecture for image restoration tasks~\cite{fang2026one,deng2025acquire,Wu2025OMGSRYO}. 
However, despite architectural differences, existing DiT-based approaches typically employ a fixed tokenization strategy that assigns uniform representational capacity across all spatial regions, without considering the varying restoration complexity of different image areas.

\subsection{Scene Text Image Restoration}
Early STIR methods~\cite{Wang2019TextSRCT,ma2022text,li2023marconet,li2025marconetplus} focus on restoring cropped words or individual text lines. These approaches aim to improve character fidelity under isolated text settings, with recent works further exploring diffusion-based restoration frameworks~\cite{zhang2024diffusion,Ye2025TextSRDS,pan2025boosting}. However, these methods assume text-only inputs and overlook the challenges of jointly restoring text content and complex scene backgrounds. 
Recent studies extend general image restoration frameworks to scene text restoration, aiming to improve the consistency between textual regions and their surrounding visual contexts.
Specifically, TADiSR~\cite{hu2026text} introduces text-aware attention; TIGER~\cite{luo2026restore} reconstructs glyph structures before image restoration; and UniT~\cite{kim2025unit} incorporates vision-language guidance. 
Unlike these methods, our work explores efficient adaptive latent token allocation for DiT-based restoration, dynamically adjusting representation capacity according to restoration demands without requiring additional text-aware supervision.

\subsection{Mixed-resolution Diffusion}
Mixed-resolution diffusion has been explored primarily for efficient image and video generation. Existing methods perform denoising at low resolutions~\cite{teng2024relay,tian2025training} or employ mixed resolutions~\cite{jeong2026training,wu2026phasealignedropemixedresolutiondiffusion}, where phase-aligned attention is adopted to facilitate mixed-resolution interaction before upsampling to a uniform high resolution representation for the subsequent denoising steps.
Foveated Diffusion~\cite{chao2026foveateddiffusionefficientspatially} further extends this idea by maintaining mixed-resolution representations throughout the entire generation process, independently decoding features of different token densities, and composing the final image in the pixel domain.  However, directly composing independently decoded features with different resolutions introduces boundary artifacts and inconsistent local textures, limiting their applicability to pixel-aligned image restoration tasks.

\section{Method}
\subsection{Overview}
\begin{figure*}[t]
\centering
\includegraphics[width=\textwidth]{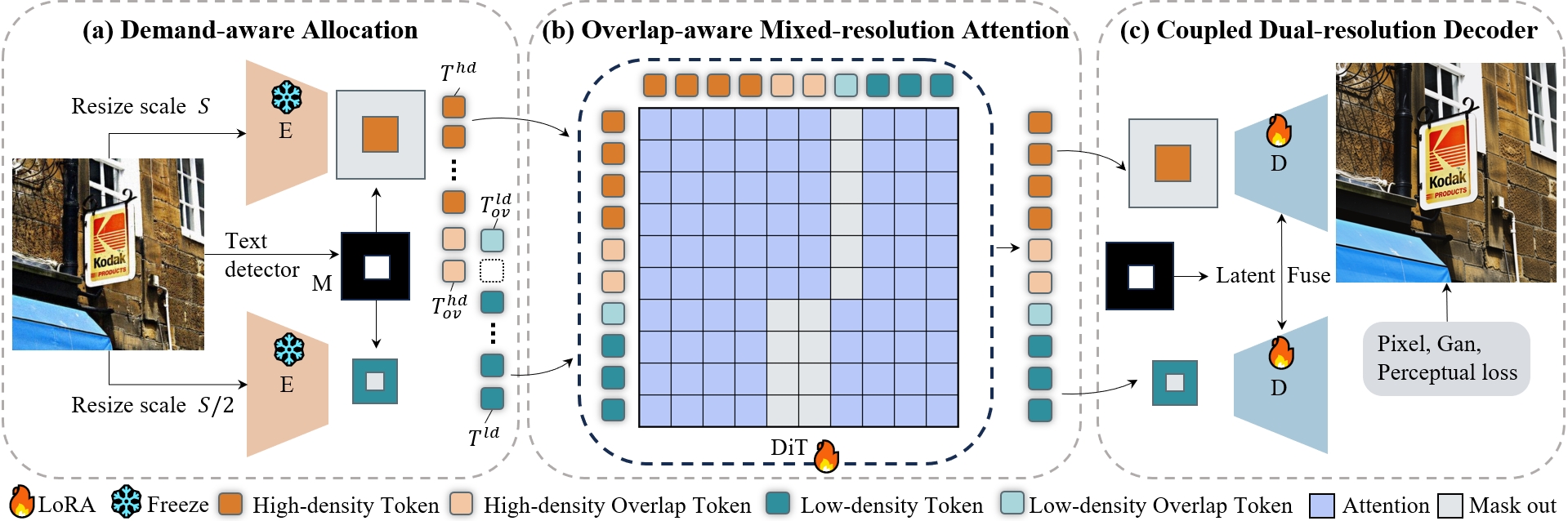}
\caption{
Overall architecture of DMRD.
}
\label{fig:framework}
\end{figure*}

The overall pipeline is illustrated in Fig.~\ref{fig:framework}.
Given a degraded scene text image, we first estimate the spatial restoration demand and construct mixed-resolution tokens with different densities for text and non-text regions (Sec.~\ref{sec:demand}).
The resulting heterogeneous tokens are then jointly processed by the diffusion model through the proposed OMA, which enables cross-resolution feature interaction while preserving feature continuity across token-density boundaries through overlap-aware attention (Sec.~\ref{sec:oma}).
Finally, the CDD progressively fuses complementary information across tokens of different densities and reconstructs the final restored image (Sec.~\ref{sec:cdd}).

\subsection{Demand-aware Token Construction}
\label{sec:demand}
A pretrained text detector is employed to estimate the binary restoration demand mask $M$, where text regions are assigned value 1, and the remaining regions are assigned value 0. For simplicity, $M$ hereafter denotes the mask projected to the corresponding space and resolution.

On the degraded image $I_d$, we construct mixed-resolution tokens with adaptive densities, as illustrated in Fig.~\ref{fig:framework}(a). Specifically, we generate two inputs with different spatial scales:
\begin{equation}
\begin{aligned}
I^{hd} &= \mathrm{Resize}(I_d,S), \\
I^{ld} &= \mathrm{Resize}(I_d,S/2),
\end{aligned}
\end{equation}
where $I^{hd}$ and $I^{ld}$ denote the high- and low-density representations, respectively. Both inputs are encoded by a shared VAE encoder $E$ and flattened into:
\begin{equation}
\begin{aligned}
t^{hd} &= \mathrm{Flatten}(E(I^{hd})), \\
t^{ld} &= \mathrm{Flatten}(E(I^{ld})).
\end{aligned}
\end{equation}

Directly partitioning tokens according to the demand mask introduces abrupt representation changes near token-density boundaries. To alleviate this abrupt transition, we explicitly introduce a narrow overlap region, allowing neighboring regions to share contextual representations:

\begin{equation}
\begin{aligned}
M^{hd} &= \mathrm{Dilate}(M,k), \\
M^{ld} &= \mathrm{Dilate}(1-M,k), \\
M^{ov} &= M^{hd}\cap M^{ld},
\end{aligned}
\end{equation}
where $k$ denotes the overlap width and is set to $2$ in our implementation. Based on these masks, high-density, low-density and overlap token groups are constructed as:
\begin{equation}
\begin{aligned}
T^{hd} &= \{t_i^{hd}\mid M^{hd}(i)=1,\ M^{ov}(i)=0\}, \\
T^{hd}_{ov} &= \{t_i^{hd}\mid M^{hd}(i)=1,\ M^{ov}(i)=1\}, \\
T^{ld} &= \{t_i^{ld}\mid M^{ld}(i)=1,\ M^{ov}(i)=0\}, \\
T^{ld}_{ov} &= \{t_i^{ld}\mid M^{ld}(i)=1,\ M^{ov}(i)=1\}.
\end{aligned}
\end{equation}

The final mixed-resolution token sequence is defined as:
\begin{equation}
T_{all}
=
T^{hd}
\cup
T^{hd}_{ov}
\cup
T^{ld}_{ov}
\cup
T^{ld}.
\end{equation}

\begin{figure}[!b]
\centering
\includegraphics[width=\linewidth]{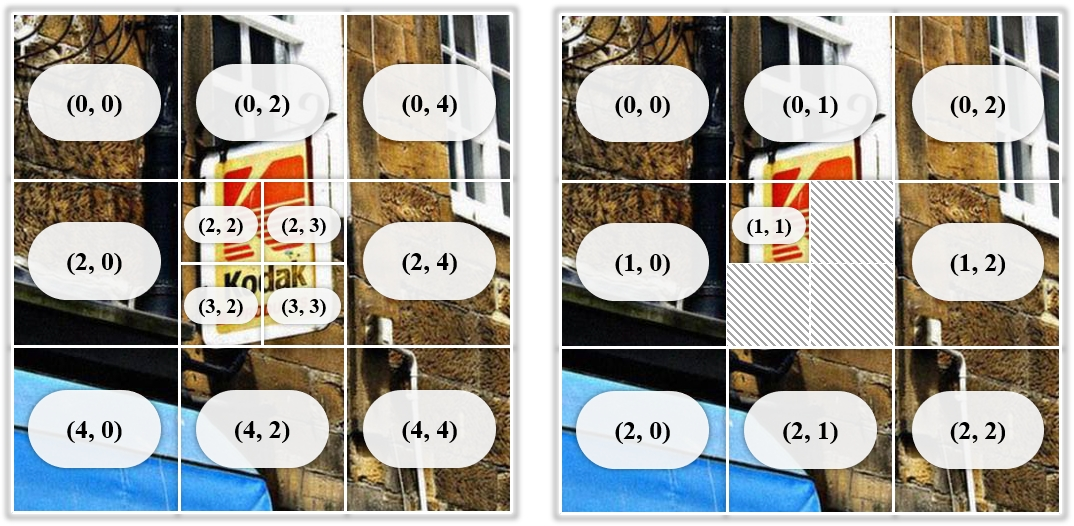}
\caption{
Resolution-aware positional encoding used in mixed-resolution attention.
(Left) High-density query: all keys share the high-density coordinate system.
(Right) Low-density query: high-density keys are subsampled and projected onto the low-density coordinate system.
}
\label{fig:attention}
\end{figure}

This demand-aware allocation concentrates high-density tokens on challenging regions while maintaining efficient token usage. The duplicated overlap tokens further provide shared contextual information across token-density boundaries, which is later exploited by OMA.

\begin{figure*}[t]
\centering
\includegraphics[width=\linewidth]{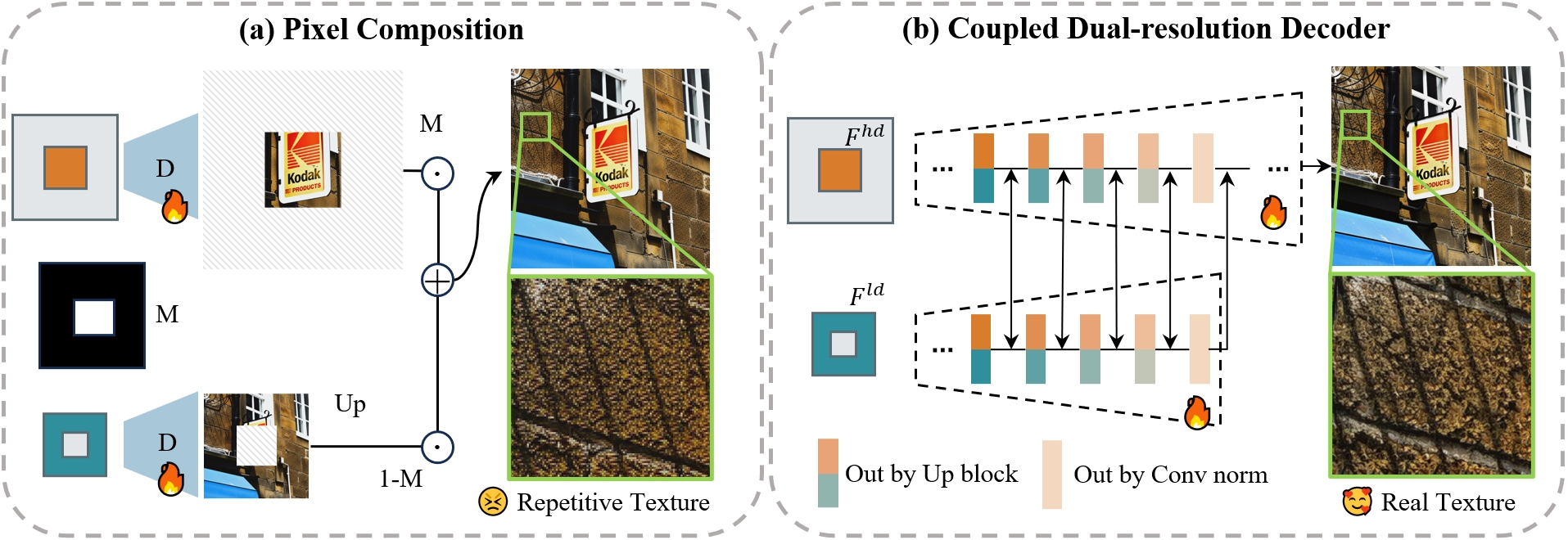}
\caption{Comparison of pixel composition using two independent decoders and the proposed Coupled Dual-resolution Decoder.}
\label{fig:couple_decoder}
\end{figure*}

\subsection{Overlap-aware Mixed-resolution Attention}
\label{sec:oma}

The proposed demand-aware token construction produces heterogeneous latent tokens with different spatial densities. Given the mixed-resolution token sequence $T_{all}$, OMA performs attention in a unified token space while maintaining density-specific positional awareness.

Specifically, following the phase-aligned attention strategy, positional encoding is determined according to the density of the query tokens, as illustrated in Fig.~\ref{fig:attention}. For high-density queries, attention is computed on the high-resolution coordinate system, allowing access to both high- and low-density tokens. For low-density queries, attention is performed on the low-resolution coordinate system, where high-density tokens are first spatially aligned through stride-2 subsampling. This query-dependent positional encoding enables cross-density feature interaction without requiring explicit token alignment.

However, overlap tokens introduce duplicated representations for identical spatial locations, since the same region is represented by both high- and low-density tokens.
Directly allowing these duplicated tokens to attend to each other results in ambiguous correspondence and redundant feature propagation.
To address this issue, OMA adopts an asymmetric visibility strategy that excludes the counterpart overlap tokens from the key set during attention computation, as illustrated in Fig.~\ref{fig:framework}(b).
Specifically, the visible key sets for high- and low-density queries are defined as:
\begin{equation}
\begin{aligned}
\mathcal K^{hd} &= T^{hd}\cup T^{hd}_{ov}\cup T^{ld}, \\
\mathcal K^{ld} &= T^{ld}\cup T^{ld}_{ov}\cup \tilde{T}^{hd},
\end{aligned}
\end{equation}
where $\tilde{T}^{hd}$ denotes stride-2 spatial subsampling of high-density tokens onto the low-density sampling grid.
By combining density-aware positional encoding and overlap-aware visibility control, OMA enables unified feature interaction across heterogeneous token representations while maintaining smooth transitions between different token densities.

\subsection{Coupled Dual-resolution Decoder}
\label{sec:cdd}
Existing mixed-resolution diffusion methods independently decode high- and low-density branches, followed by pixel composition to obtain the final image. Although effective for image generation, such a decoding paradigm is less suitable for pixel-aligned image restoration, where spatial correspondence between the input and output must be strictly preserved. Independently reconstructed branches may produce inconsistent local details and feature discontinuities near token-density boundaries, resulting in visible boundary artifacts after composition. A straightforward solution is to equip the decoder with an additional adapter to handle mixed-resolution latent representations. However, since the high- and low-density branches still possess different representational capacities, the adapted decoder is forced to recover high-frequency details from insufficient low-density features, leading to repetitive textures and structural artifacts, as illustrated in Fig.~\ref{fig:couple_decoder}(a).

Instead of separately decoding the high- and low-density branches, we progressively exchange information between them throughout the decoder and perform image reconstruction only once from a unified latent representation. 
Specifically, cross-density feature interaction is introduced after each upsampling block and once before the final output projection (ConvOutNorm). At each stage, high-density features receive complementary background information from low-density features, while the low-density branch receives complementary text-region features, as shown in Fig.~\ref{fig:couple_decoder}(b):
\begin{equation}
\begin{aligned}
F^{hd} &\leftarrow
M\odot F^{hd}
+(1-M)\odot \Phi(\uparrow\!F^{ld},F^{hd}),\\
F^{ld} &\leftarrow
(1-M)\odot F^{ld}
+M\odot \Phi(\downarrow\!F^{hd},F^{ld}),
\end{aligned}
\end{equation}
where $\uparrow(\cdot)$ and $\downarrow(\cdot)$ denote upsampling and downsampling operations, respectively, and $\Phi(A,B)=\lambda A+(1-\lambda)B$ denotes parameter-free weighted fusion with a fixed $\lambda=0.5$.

Through this progressive coupling, the low-density branch provides complementary context to the high-density branch, enabling unified reconstruction while avoiding supervision mismatch caused by
independently decoding heterogeneous representations.

\begin{table*}[t]
\centering
\setlength{\tabcolsep}{4pt}
\renewcommand{\arraystretch}{1.0}
\resizebox{\linewidth}{!}{
\begin{tabular}{c|cccccc|ccccc}
\toprule

\multirow{2}{*}{\textbf{Method}}
&
\multicolumn{6}{c}{\textbf{Image Quality}}
&
\multicolumn{4}{|c}{\textbf{Text Recognition}}
\\

\cmidrule(r){2-7}
\cmidrule(l){8-11}

& \textbf{FID}$\downarrow$ & \textbf{PSNR}$\uparrow$ & \textbf{NIQE}$\downarrow$
& \textbf{MUSIQ}$\uparrow$ & \textbf{C-IQA+}$\uparrow$ & \textbf{LIQE}$\uparrow$
& \textbf{NED} $\downarrow$ & \textbf{OCR-A} $\uparrow$ 
& \textbf{OCR-A$_{\mathrm{L}}$} $\uparrow$ 
& \textbf{OCR-A$_{\mathrm{S}}$} $\uparrow$
\\

\midrule

OSE-Diff
& 57.15 & 19.13 & 6.6763 & 68.84  & 0.6563 & 4.5036 
& 0.7241 %
& 54.85\% & 80.36\% & 50.51\% \\

PiSA-SR
& 52.05 & 19.28 & 6.5363 & 69.90  & 0.6742 & 4.6799 
& 0.6475 & 60.17\% & 82.54\% & 56.37\% \\

HYPIR
& 56.17 & 17.52 & 6.5807 & 68.17 & 0.6543 & 4.4401 
& 0.7054 & 54.40\% & 79.72\% & 50.10\% \\

TSD-SR
& 53.52 & 18.20 & 6.5821 & 70.39 & 0.6823 & 4.5734
& 0.5973 & 61.84\% & 82.57\% & 58.32\% \\

TVT
& 52.74 & 19.30 & 7.0642 & 70.14 & 0.6706 & 4.6481 
& 0.6756 & 55.82\% & 81.43\% & 51.48\% \\

\midrule
\midrule

OMGSR
& \best{45.11} & 20.05 & 6.4637 & 68.72 & 0.6701 & 4.5681 
& 0.4948 
& 68.68\% & 85.81\% & 65.77\% \\

OMGSR \textbf{w/ DMRD}
& 49.19 & \best{20.11} & \best{6.4153} & \best{69.61} & \best{0.6768} & \best{4.6317} 
& \best{0.3284} & \best{79.51\%} & \best{86.09\%} & \best{78.39\%} \\

\cmidrule(lr){1-11}

ODTSR
& 47.82 & 18.37 & 6.7380 & \best{70.38} & \best{0.7039} & \best{4.7444} 
& 0.6325 & 61.78\% & 81.81\% & 58.38\% \\

ODTSR \textbf{w/ DMRD}
& \best{43.71} & \best{19.52} & \best{5.8206} & 69.61 & 0.6892 & 4.6046 
& \best{0.3605} & \best{77.75\%} & \best{85.78\%} & \best{76.39\%} \\

\bottomrule
\end{tabular}}
\caption{
Comparison on the RealCE benchmark.
For OMGSR and ODTSR, our DMRD framework is evaluated under a computational budget comparable to the baseline, with restored images resized to the GT resolution before evaluation.
}
\label{tab:main_results}
\end{table*}

\begin{table*}[t]
\centering

\setlength{\tabcolsep}{4pt}
\renewcommand{\arraystretch}{1.0}
\resizebox{\linewidth}{!}{
\begin{tabular}{c|c|cccccc|cccc}
\toprule
\multirow{2}{*}{\textbf{Dataset}}
&
\multirow{2}{*}{\textbf{Method}}
&
\multicolumn{6}{c}{\textbf{Image Quality}}
&
\multicolumn{4}{|c}{\textbf{Text Recognition}}
\\

\cmidrule(r){3-8}
\cmidrule(l){9-12}

&
& \textbf{FID}$\downarrow$ & \textbf{PSNR}$\uparrow$ & \textbf{NIQE}$\downarrow$
& \textbf{MUSIQ}$\uparrow$ & \textbf{C-IQA+}$\uparrow$ & \textbf{LIQE}$\uparrow$
& \textbf{NED}$\downarrow$ & \textbf{OCR-A} $\uparrow$
& \textbf{OCR-A$_{\mathrm{L}}$} $\uparrow$
& \textbf{OCR-A$_{\mathrm{S}}$} $\uparrow$ 
\\

\midrule
\multirow{5}{*}{WeEdit}

& OMGSR
& \best{12.98} & 23.32 & 7.2482 & 70.40 
& \best{0.6835} & \best{4.5944} & 0.6382 & 49.78\% & 80.52\% & 48.63\%  \\

& OMGSR \textbf{w/ DMRD}
& 13.86 & \best{23.55} & \best{6.5412} & \best{70.45} 
& 0.6704 & 4.5124 & \best{0.6011} & \best{51.58\%} & \best{80.99\%} & \best{50.48\%} \\

\cmidrule(lr){2-12}

& ODTSR
& 15.24 & 20.56 & 6.1411 & \best{71.87} 
& \best{0.7041} & \best{4.7024} & 0.8049 & 39.27\% & 75.89\% & 37.89\% \\

& ODTSR \textbf{w/ DMRD}
& \best{12.12} & \best{22.46} & \best{5.6947} 
& 70.94 & 0.6796 & 4.5553 & \best{0.6866} & \best{46.27\%} & \best{79.16\%} 
& \best{45.04\%}  \\

\midrule
\midrule
\multirow{5}{*}{UZ-ST}

& OMGSR
& \best{38.53} & \best{24.13} & 6.5701 & 68.48 & 0.6627 & 4.4379
& 0.5620 & 59.47\% & 80.22\% & 52.34\%
\\

& OMGSR \textbf{w/ DMRD}
& 42.58 & 24.03 & \best{6.4207} & \best{70.03} & \best{0.6759} & \best{4.6029} 
& \best{0.4982} & \best{63.22\%} & \best{80.66\%} & \best{57.24\%}
\\

\cmidrule(lr){2-12}

& ODTSR
& 40.60 & 22.97 & 6.8239 & 62.86 & 0.6359 & 3.3541 & 0.6269
& 56.59\% & 78.99\% & 48.90\%
\\

& ODTSR \textbf{w/ DMRD}
& \best{37.28} & \best{23.61} & \best{5.5083} & \best{65.31} & \best{0.6532}
& \best{3.6629} & \best{0.5078} & \best{63.06\%} & \best{81.32\%} & \best{56.79\%}
\\

\bottomrule
\end{tabular}
}
\caption{
Comparison on the UZ-ST and WeEdit benchmarks.
Our DMRD framework is evaluated under a computational budget comparable to each baseline, and restored images are resized to the GT resolution before computing metrics.
}
\label{tab:main_results_2}
\end{table*}

\begin{figure*}[!t]
\centering
\includegraphics[width=\textwidth]{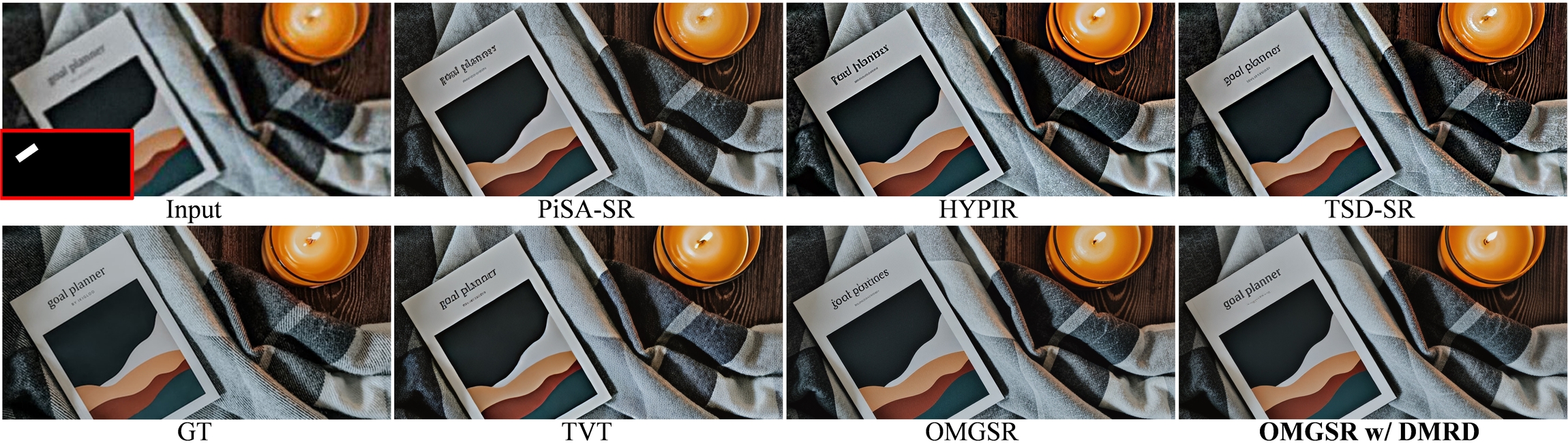}
\includegraphics[width=\textwidth]{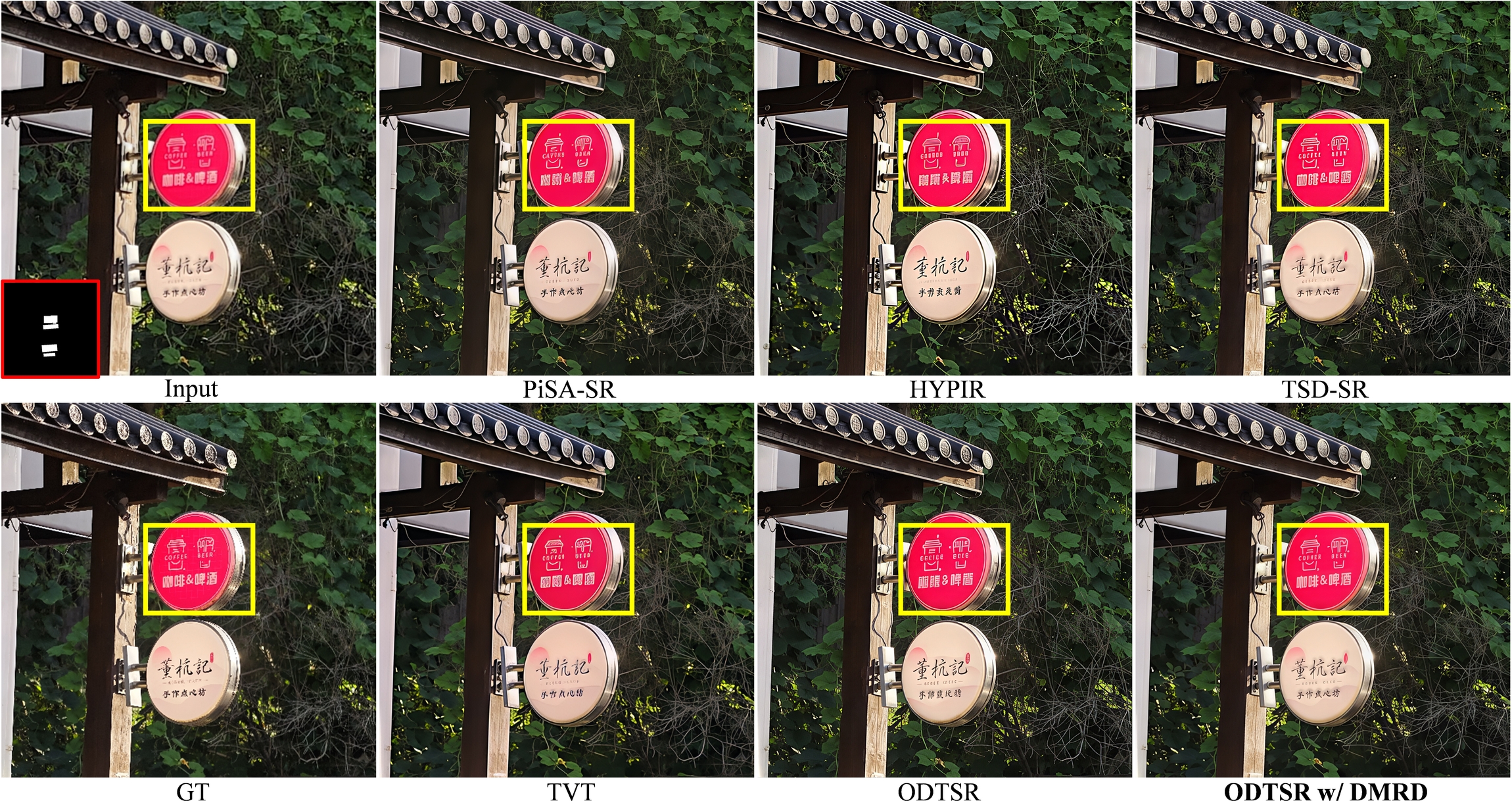}
\caption{
Qualitative comparison on STIR. DMRD restores recognizable English and Chinese text while preserving faithful background appearance.
}
\label{fig:qualitative}
\end{figure*}

\subsection{Training Objectives}
The proposed framework does not need to introduce additional optimization objectives. We inherit the original training losses of the underlying DiT-based restoration model, while fine-tuning the CDD module using LoRA~\cite{hu2022lora}. Following the baseline OMGSR~\cite{Wu2025OMGSRYO}, the overall objective is the same as:
\begin{equation}
\mathcal{L}
=
\lambda_{lat}\mathcal{L}_{lat}
+
\lambda_{1}\mathcal{L}_{1}
+
\lambda_{perc}\mathcal{L}_{perc}
+
\lambda_{adv}\mathcal{L}_{adv},
\end{equation}
where $\mathcal{L}_{lat}$, $\mathcal{L}_{1}$, $\mathcal{L}_{perc}$, and $\mathcal{L}_{adv}$ denote the latent, pixel, perceptual, and adversarial losses, respectively.

\section{Experiments}
\subsection{Experimental Setup}
\subsubsection{Implementation Details}
We instantiate DMRD on two representative DiT-based image restoration models, OMGSR and ODTSR~\cite{fang2026one}, following their official training pipelines. Each baseline retains its original optimization settings for fair comparison. Training masks are randomly generated for robustness, while PPOCR~\cite{cui2025paddleocr30technicalreport} estimates demand masks at inference. Source and GT images are $512\times512$. $S$ denotes the intermediate processing resolution, and outputs are resized to $512\times512$ for evaluation.

\subsubsection{Datasets}
Following OMGSR and ODTSR, we train all models on LSDIR~\cite{li2023lsdir} and FFHQ~\cite{karras2019style} using the Real-ESRGAN~\cite{wang2021real} degradation pipeline. We evaluate on three benchmarks covering both real-world and synthetic scene text restoration: RealCE~\cite{ma2023benchmark}, UZ-ST~\cite{luo2026restore}, and WeEdit~\cite{zhang2026weedit}. WeEdit is synthesized using the same degradation pipeline as training to evaluate generalization under diverse layouts and scenes.

\subsubsection{Evaluation Metrics}
We evaluate restoration performance using both text recognition and image quality metrics.
Following previous scene text restoration works, OCR Accuracy (OCR-A)~\cite{luo2026restore} and Normalized Edit Distance (NED)~\cite{ma2023benchmark} are computed as
\begin{equation}
\text{OCR-A}=1-\frac{D(S_r,S_{gt})}
{|S_r|+|S_{gt}|},
\end{equation}
\begin{equation}
\text{NED}=\frac{D(S_r,S_{gt})}
{\max(|S_r|,|S_{gt}|)},
\end{equation}
where $S_r$ and $S_{gt}$ denote the recognized and ground-truth text sequences, respectively, and $D(\cdot,\cdot)$ denotes the Levenshtein edit distance.
To further evaluate different text scales, we additionally report OCR-A$_{\mathrm{S}}$ and OCR-A$_{\mathrm{L}}$, computed on text bounding-box heights smaller than $H/8$ and greater than $H/8$, respectively, where $H$ is the image height.
For image quality evaluation, we report PSNR~\cite{wang2004image}, FID~\cite{heusel2017gans}, NIQE~\cite{mittal2012making}, MUSIQ~\cite{ke2021musiq}, CLIP-IQA+ (C-IQA+)~\cite{wang2022exploring}, LIQE~\cite{zhang2023blind} to measure reconstruction fidelity and perceptual quality.

\subsubsection{Compared Methods}
We further compare with recent restoration methods, including OSE-Diff~\cite{wu2024one}, PiSA-SR~\cite{sun2025pixel}, HYPIR~\cite{lin2025harnessing}, TSD-SR~\cite{dong2025tsd}, and TVT~\cite{yi2025fine}, using their released checkpoints and all methods are evaluated under their default settings.

\subsection{Comparison with State-of-the-art}
Table~\ref{tab:main_results} reports comparisons on the RealCE benchmark. Our DMRD consistently improves performances across both DiT-based baselines, with the largest gains observed on OCR-A$_{\mathrm{S}}$, indicating that reallocating token density is especially beneficial for complex small text, where conventional uniform tokenization lacks sufficient representation capacity. Meanwhile, image quality is consistently maintained or improved. 
Table~\ref{tab:main_results_2} reports results on UZ-ST and WeEdit, where consistent improvements across real-world and synthetic benchmarks demonstrate the robustness of the proposed framework under diverse scene layouts and degradation conditions.

\begin{table}[htb]
\centering

\setlength{\tabcolsep}{5pt}
\begin{tabular}{c|cc|cc}
\toprule
\multirow{2}{*}{$S$}
&
\multicolumn{2}{c|}{OMGSR}
&
\multicolumn{2}{c}{OMGSR \textbf{w/ DMRD}}\\
\cmidrule(r){2-3}
\cmidrule(l){4-5}
& GFLOPs & OCR-A & GFLOPs & OCR-A\\
\midrule

512
& 32,879 & 49.91\%
& \textbf{27,975} & \textbf{57.13\%}\\
768
& 64,515 & 60.85\%
& \textbf{48,886} & \textbf{68.13\%}\\
1024
& 113,022 & 68.68\%
& \textbf{78,333} & \textbf{75.22\%}\\
1280
& 182,617 & 74.45\%
& \textbf{117,377} & \textbf{79.51\%}\\
1536
& 278,721 & 77.98\%
& \textbf{167,876} & \textbf{81.33\%}\\
\bottomrule
\end{tabular}
\caption{Computational efficiency comparison under different processing resolutions. Baseline with our DMRD consistently achieves higher OCR-A with fewer GFLOPs.}
\label{tab:efficiency}
\end{table}

\subsubsection{Computational Efficiency Analysis}
As shown in Table~\ref{tab:efficiency}, DMRD consistently achieves higher OCR-A across resolutions, while its computational savings become more pronounced at higher resolutions. Specifically, the full OMGSR inference pipeline at S=1024 requires 113,022 GFLOPs (Encoder: 4,883; DiT: 97,668; Decoder: 10,472), while DMRD at S=1280 requires 117,377 GFLOPs (PPOCR: 136; Dual Encoders: 9,888; DiT: 86,534; CDD: 20,819). DMRD improves OCR-A from 68.68\% to 79.51\% with only 3.9\% additional computation, demonstrating the efficiency of demand-aware token allocation over uniform resolution scaling.

\subsubsection{Qualitative Comparison}
In Fig.~\ref{fig:qualitative}, the lower-left corner of each input visualizes the restoration demand mask generated by PPOCR. Existing restoration methods, including the original OMGSR and ODTSR baselines, fail to recover readable English and Chinese text. In contrast, DMRD restores correct characters while preserving faithful background appearance. Additional qualitative results are provided in the supplementary materials.

\subsection{Ablation Study}
We progressively incorporate the proposed OMA and CDD into DMRD to evaluate their respective contributions. Table~\ref{tab:decoder} summarizes the quantitative results, while Fig.~\ref{fig:overlap_ablation} presents the corresponding qualitative comparisons.

\subsubsection{Effectiveness of OMA}
\begin{figure}[ht]
\centering
\includegraphics[width=\linewidth]{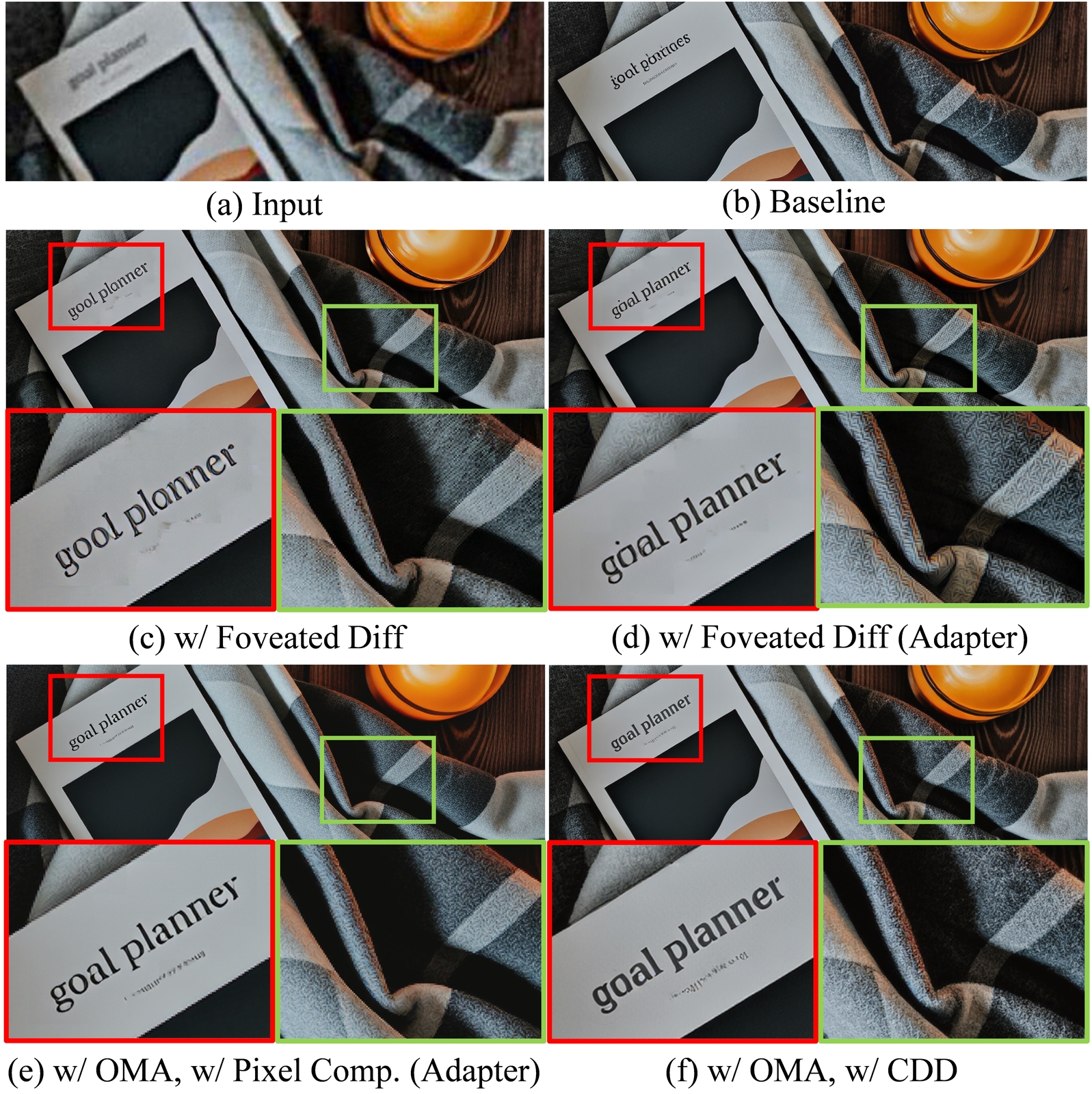}
\caption{
Qualitative ablation of the proposed DMRD framework.
The red boxes compare boundary consistency enabled by OMA, while the green boxes compare texture reconstruction using pixel composition and the proposed CDD.
}
\label{fig:overlap_ablation}
\end{figure}

Rows (2)--(4) in Table~\ref{tab:decoder} correspond to Fig.~\ref{fig:overlap_ablation}(c--e), where the \textbf{red boxes} visualize the transition between different token densities. Compared with the original foveated diffusion (c), adapting the decoder (d) improves  text recognizability but boundary discontinuities remain visible. After introducing OMA (e), the transition becomes spatially continuous without affecting the surrounding structures. Since OMA only modifies feature interaction around a narrow overlap region, its primary benefit is reflected in boundary quality rather than global quantitative metrics.

\subsubsection{Effectiveness of CDD}
The \textbf{green boxes} in Fig.~\ref{fig:overlap_ablation} compare different decoding strategies. Both the original foveated diffusion (c,d) and its OMA variant (e) reconstruct images through pixel composition. While decoder adaptation improves text restoration, it also introduces repetitive high-frequency textures owing to the representational mismatch between heterogeneous latent branches. Replacing pixel composition with the proposed CDD (f) enables unified latent reconstruction through progressive cross-density feature interaction, effectively suppressing repetitive textures while recovering realistic high-resolution details, leading to the best quantitative performance in Table~\ref{tab:decoder}.

\begin{table}[htb]
\centering
\resizebox{\linewidth}{!}{
\setlength{\tabcolsep}{5pt}
\begin{tabular}{lcccc}
\toprule
Configuration
& PSNR$\uparrow$ & MUSIQ$\uparrow$ & LIQE$\uparrow$ 
& OCR-A$\uparrow$ \\
\midrule
Baseline
&20.05  &68.72 &4.5681 & 68.68\%  \\
w/ Foveated Diff~\cite{chao2026foveateddiffusionefficientspatially}
&19.91  &68.76 &4.5317 & 77.72\%  \\
w/ Foveated Diff (Adapter)
&20.12  &69.37 &4.5693 & 78.32\%  \\
w/ OMA, w/ Pixel Comp.(Adapter)
&\textbf{20.36} &68.94  &4.5364  & 78.80\% \\ 
w/ OMA, w/ CDD
&20.11 & \textbf{69.60} & \textbf{4.6317} & \textbf{79.51\%} \\
\bottomrule
\end{tabular}}
\caption{
Progressive ablation of DMRD.
Rows (1)--(5) correspond to Fig.~\ref{fig:overlap_ablation}(b)--(f), respectively.
}
\label{tab:decoder}
\end{table}

\subsubsection{Additional Ablation Studies}
Further comparisons with state-of-the-art methods, ablations of key design choices, and robustness evaluations against text detection errors are provided in the supplementary materials.

\subsection{Generalization Beyond STIR}
\begin{figure}[!htb]
\centering
\includegraphics[width=\linewidth]{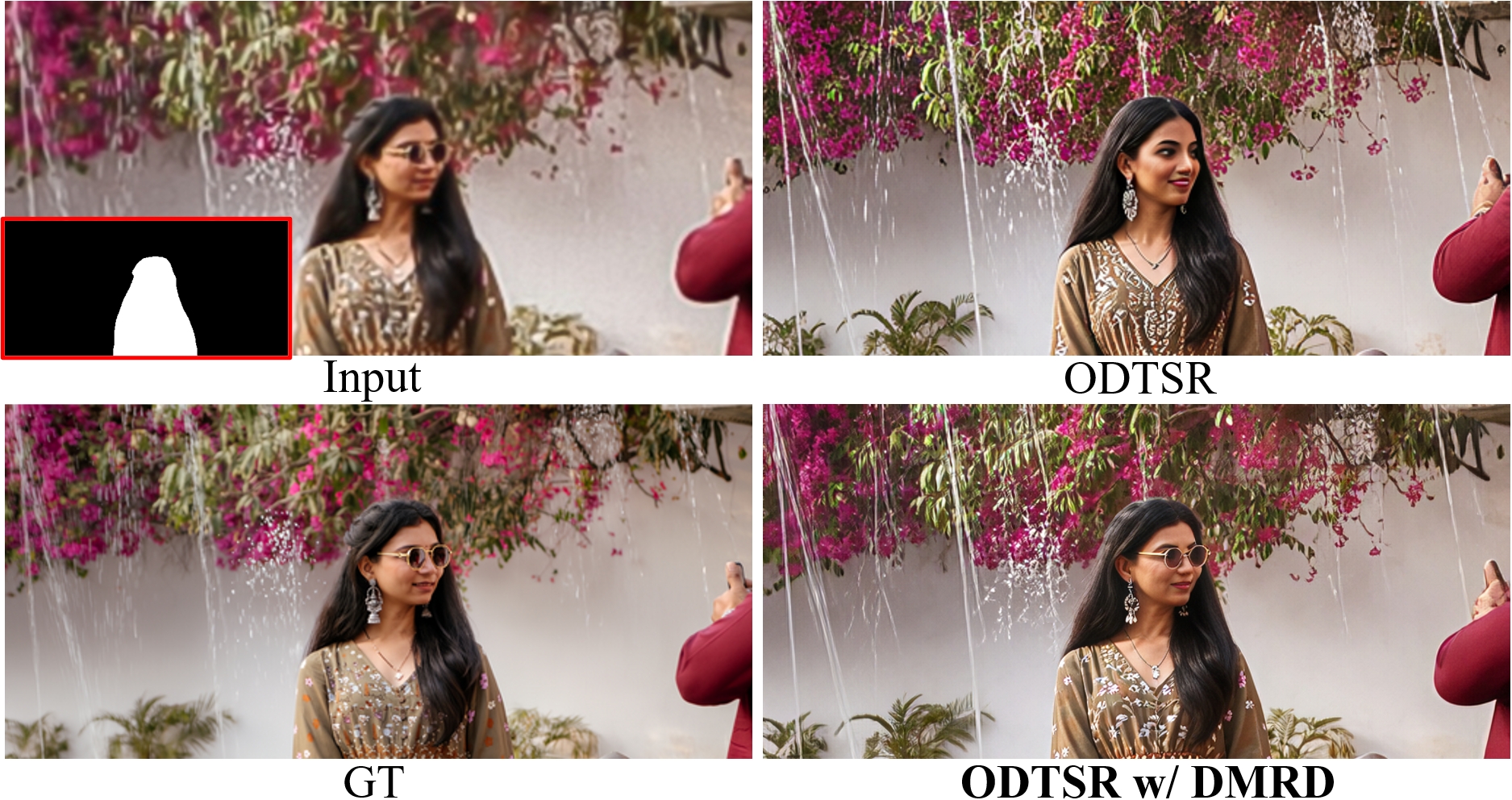}
\caption{
Generalization to Real-ISR
}
\label{fig:real_isr}
\end{figure}

We further investigate whether DMRD benefits Real-ISR using salient masks from a pretrained model~\cite{qin2020u2}, and evaluate it on ScreenSR~\cite{wu2026vosr}. As shown in Table~\ref{tab:generalization} and Fig.~\ref{fig:real_isr}, DMRD consistently improves fidelity and perceptual quality.

\begin{table}[htb]
\centering

\resizebox{\linewidth}{!}{
\setlength{\tabcolsep}{5pt}
\begin{tabular}{lccccc}
\toprule
Method
& FID$\downarrow$ & LPIPS$\downarrow$ & PSNR$\uparrow$
& SSIM$\uparrow$ & NIQE$\downarrow$\\
\midrule
ODTSR
& 65.42 & 0.2118 & 20.52 & 0.587 & 4.878\\
\textbf{ODTSR w/ DMRD}
& \textbf{54.63} & \textbf{0.1767} & \textbf{22.47} 
& \textbf{0.666} & \textbf{4.037}\\
\bottomrule
\end{tabular}}
\caption{Generalization to Real-ISR on ScreenSR.}
\label{tab:generalization}
\end{table}

\section{Conclusion}
In this work, we propose Demand-Aware Mixed-Resolution Diffusion--DMRD, which dynamically allocates representation capacity according to spatial restoration demands for scene text restoration. By introducing OMA and CDD, DMRD enables effective cross-resolution interaction and consistent reconstruction with improved efficiency. Extensive experiments demonstrate that DMRD achieves state-of-the-art performance across multiple benchmarks and DiT backbones. This work highlights the effectiveness of demand-aware diffusion and mixed-resolution modeling for efficient image restoration and broader image-to-image tasks.


\bibliography{aaai2027}


\clearpage


\section*{Supplementary material}

# Supplementary Material for Demand-Aware Mixed Resolution Diffusion for Scene Text Image Restoration

## 1 Additional Ablation Studies

### 1.1 Effectiveness of Demand-aware Mixed-resolution Modeling.

In Table 1 and Fig. 1, we investigate how the Mixed-resolution diffusion is progressively adapted to STIR. In Fig. 1(b), directly introducing Mixed-resolution token allocation improves text readability but degrades overall image quality, because conventional self-attention cannot establish correct correspondences between heterogeneous token grids. Fig. 1(c), replacing it with Phase-aligned attention strategy restores the background consistency and improves text legibility, demonstrating that density-aware positional encoding is essential for heterogeneous token interaction. Fig. 1(d), further adapting the DiT substantially improves OCR Accuracy, indicating that the diffusion backbone gradually learns to model heterogeneous token representations.

| Method | OCR-A↑ | MUSIC↑ |
|---|---|---|
| Baseline | 68.68% | 68.72 |
| + Mix-Res | 69.63% | 61.59 |
| + Mix-Res + Mix-Attn | 69.65% | 67.45 |
| + Mix-Res + Mix-Attn + DiT-Adapts | **77.72%** | **68.76** |

Table 1: Progressive adaptation of Mixed-resolution to STIR.

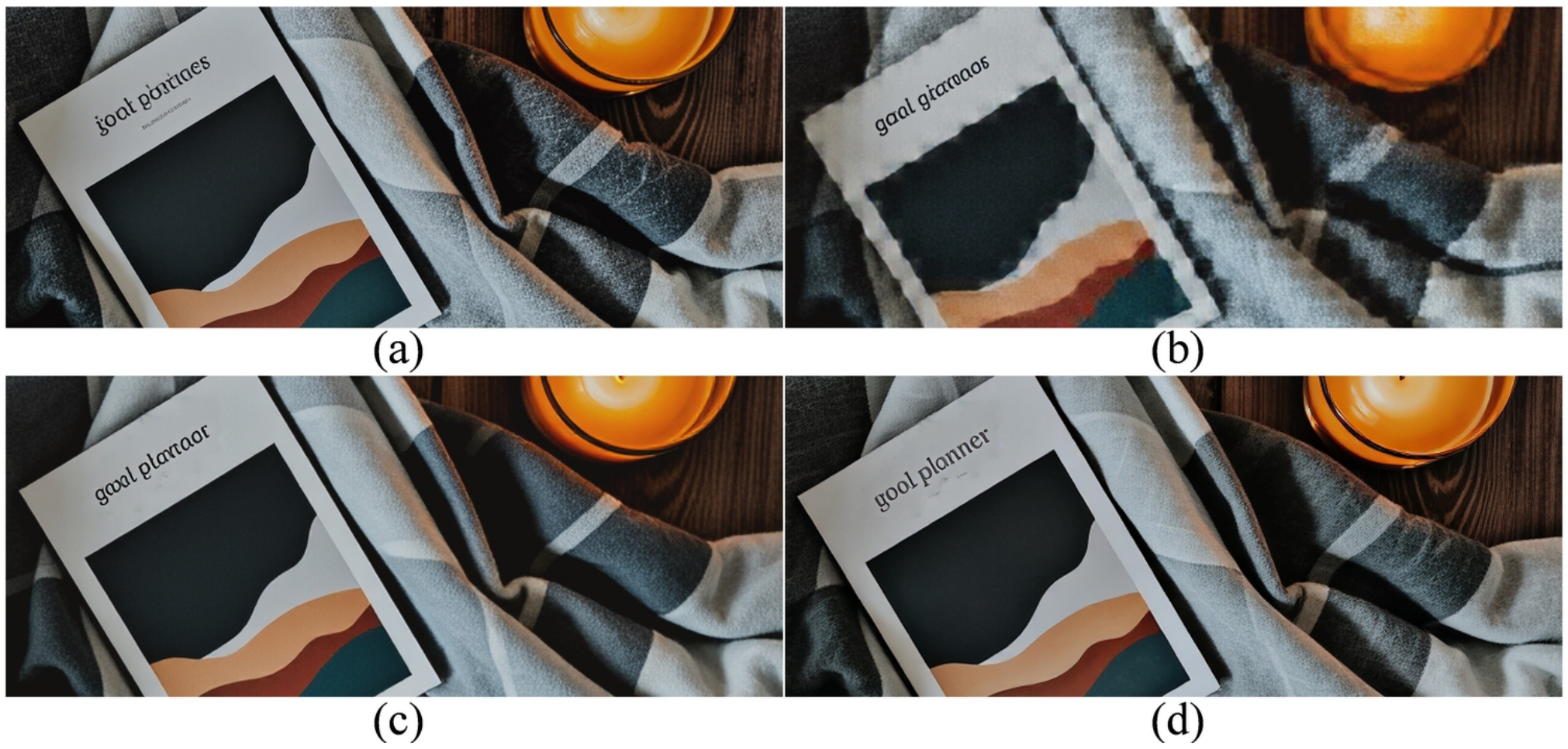


Figure 1: Progressive adaptation of Mixed-resolution to STIR. (a) Baseline. (b) + Mix-resolution token allocation. (c) + Phase-aligned attention strategy. (d) Adapt DiT.

## 1.2 Effectiveness of Overlap-aware Key Visibility strategy

To isolate the effect of the proposed Overlap-aware Key Visibility strategy, we compare different attention variants while keeping all other components unchanged. Figure 2 shows representative boundary regions. The first row is the input image, and the lower-left corner of each input contains the corresponding restoration demand mask predicted by PPOCR. All examples are cropped from the full restored images for clearer visualization.

The second row uses the original Foveated Diffusion attention, which shows noticeable discontinuities at the boundary between high- and low-density regions. In the third row, overlap tokens are introduced but remain mutually visible, which smooths the boundary to some extent but also causes ambiguous token interactions and misaligned structures. In the fourth row, our overlap-aware key visibility strategy prevents duplicated overlap tokens from attending to each other, eliminating the ambiguity, and boundary discontinuities are largely removed. Please zoom in for a better view.

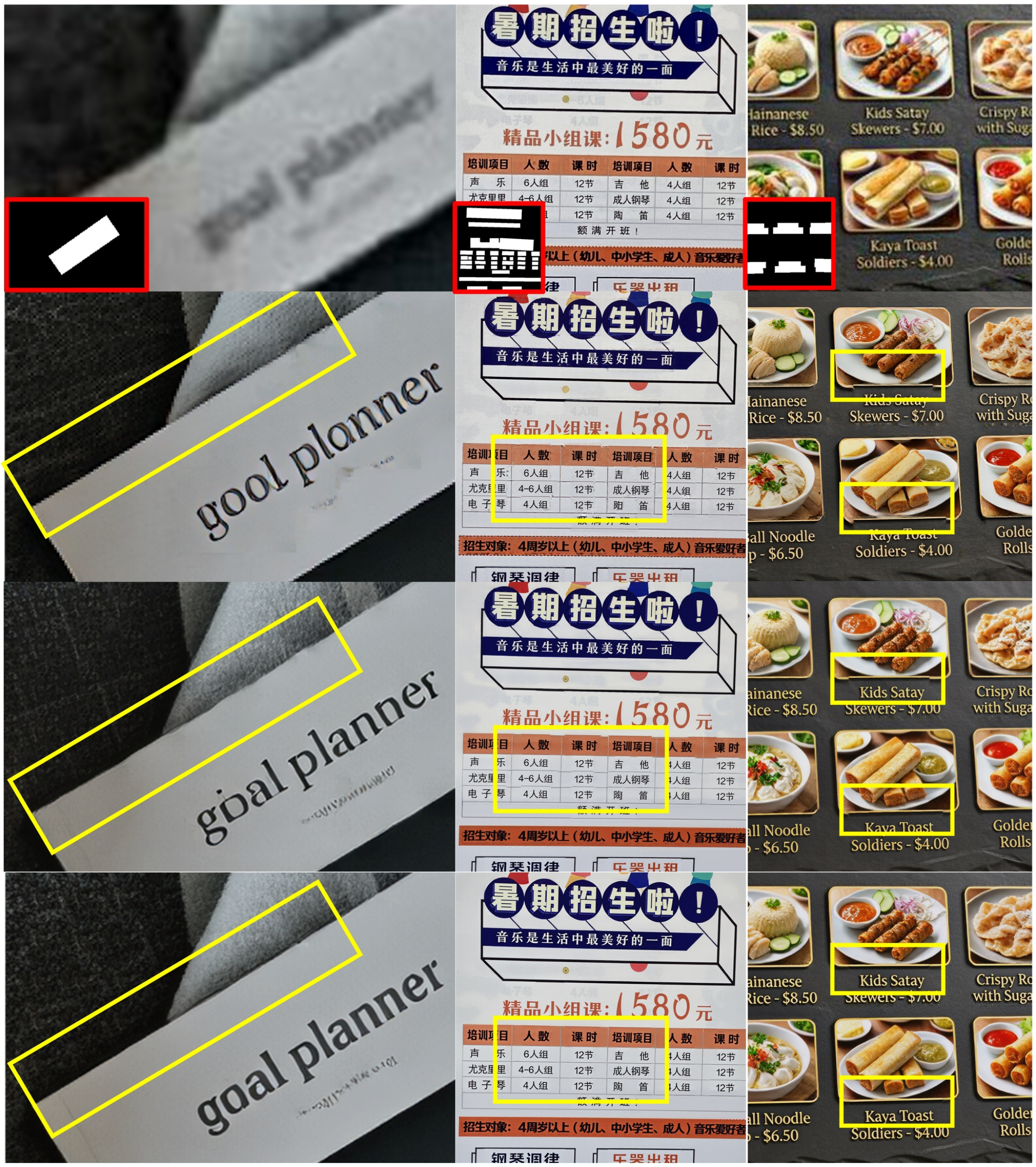


Figure 2: Effectiveness of Overlap-aware Key Visibility strategy. From top to bottom: input, original Foveated Diffusion, overlap-token variant with full mutual visibility, and the proposed Overlap-aware Key Visibility strategy.

To further quantify the effectiveness of the proposed Overlap-aware Key Visibility strategy, we conduct pairwise comparisons between mutual visibility and our proposed restricted visibility. The results show that our strategy achieves an 85.5% win rate in FGResQ pairwise preference and a 79.9% win rate in score-based evaluation. Both evaluations consistently favor the proposed restricted visibility, validating its effectiveness in reducing attention ambiguity and improving restoration quality.

## 2 Quantitative Comparisons with State-of-the-Art Methods

We further compare DMRD with TADiSR, TIGER, and UniT under the same evaluation protocol. GFLOPs are averaged over the entire RealCE-val set. Our controlled comparison uses general-scene training data, whereas TADiSR and TIGER are trained on text-specific data, including RealCE with manually corrected annotations, and UniT uses SA-Text. Thus, RealCE evaluation is in-domain for TADiSR and TIGER but cross-dataset for UniT, which may partly explain the differences in OCR-A.

As shown in Table 2, TADiSR and TIGER achieve higher OCR-A than DMRD, while DMRD obtains better MUSIQ and MANIQA scores, indicating better perceptual quality. In terms of computational cost, TADiSR, TIGER, and UniT require approximately $3.6\times$, $17.7\times$, and $3.1\times$ the GFLOPs of OMGSR w/ DMRD, respectively. Their higher costs are associated with multi-step denoising and additional ControlNet branches in TADiSR and TIGER. UniT is evaluated at its TSM training resolution of 512 to avoid artifacts at 1024. Overall, DMRD offers a favorable balance between computational efficiency, text recognition, and perceptual quality.

| Method | GFLOPs↓ | Resolution | OCR-A↑ | MUSIQ↑ | MANIQA↑ |
| --- | --- | --- | --- | --- | --- |
| TADiSR | 420,370 | 1024 | **86.65%** | 65.6183 | 0.4989 |
| TIGER | 2,074,335 | 1024 | 85.14% | 66.1913 | 0.5073 |
| UniT | 359,382 | 512 | 48.38% | 66.8188 | 0.5585 |
| OMGSR | **113,022** | 1024 | 68.68% | 68.7184 | 0.5703 |
| **OMGSR w/ DMRD** | 117,377 | 1280 | 79.51% | **69.6049** | **0.5794** |

Table 2: Quantitative comparison with state-of-the-art methods on the RealCE-val set. GFLOPs are averaged over the entire evaluation set.

## 3 Robustness to Text Detection Errors

To evaluate the robustness of DMRD to text detection errors, we compare PPOCR-derived masks with ground-truth (GT) masks on the UZ-ST dataset. As shown in Table 3, using PPOCR masks results in a minor decrease in OCR-A from 64.04% to 63.22% and a slight increase in NED from 0.4927 to 0.4982, while reducing GFLOPs from 102,322 to 100,106. These results indicate that DMRD is robust to the detection errors observed in our experiments, as it relies on approximate text-region localization rather than precise pixel-level segmentation.

| Mask | GFLOPs↓ | OCR-A↑ | NED↓ |
| --- | --- | --- | --- |
| GT | 102,322 | **64.04%** | **0.4927** |
| PPOCR | **100,106** | 63.22% | 0.4982 |

Table 3: Robustness evaluation using ground-truth and PPOCR-derived restoration demand masks on UZ-ST.

# 4 More qualitative Comparisons

We provide additional visual results on real-world and synthetic datasets compared with state-of-the-art methods. Figure 3 presents the visual results on the RealCE dataset. Figure 4 presents the visual results on the UZ-ST dataset. Figure 5 presents the visual results on the WeTextEdit dataset. Our DMRD achieves the best performance in terms of OCR-A and image quality. Please zoom in for a better view.

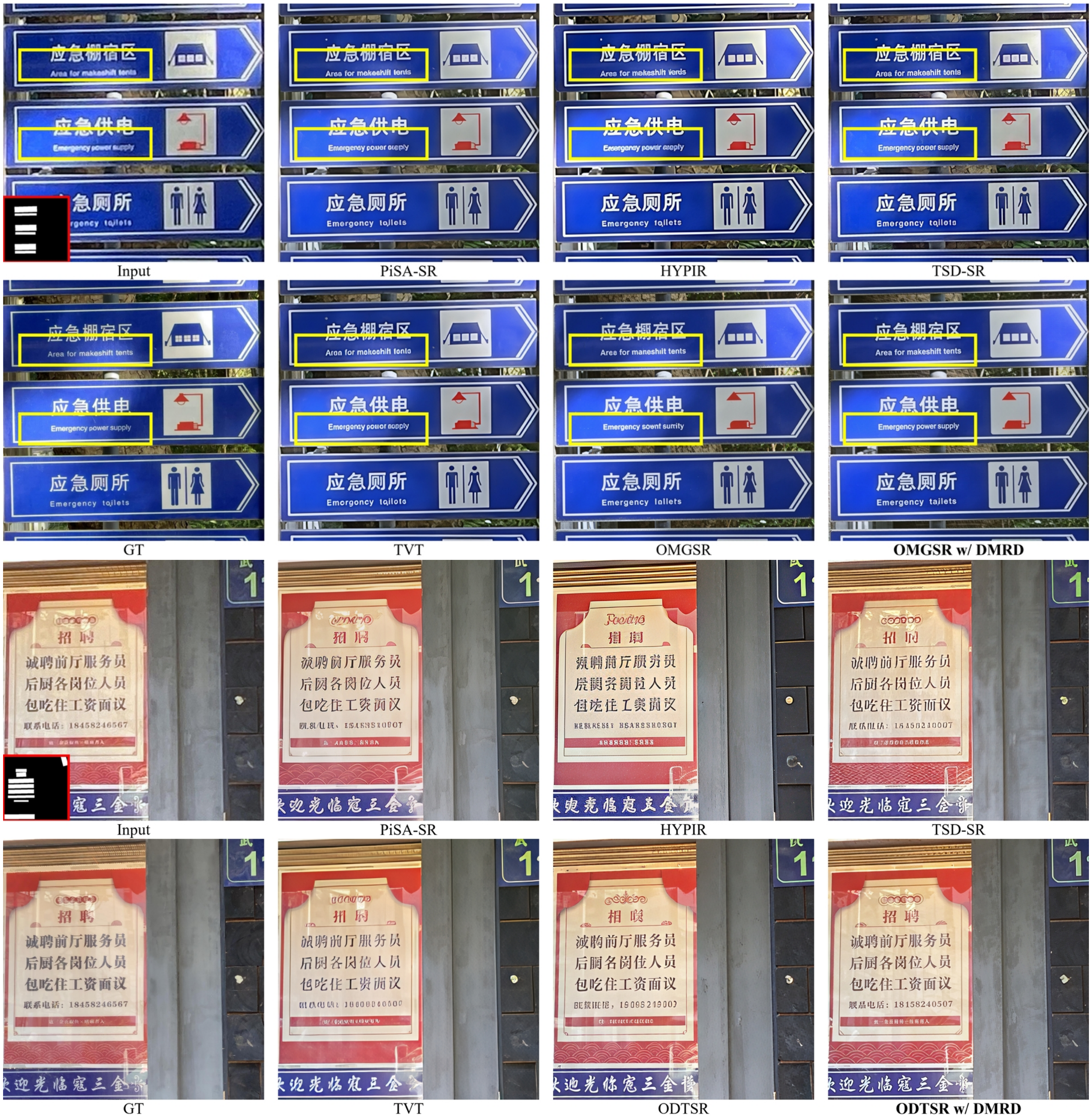


Figure 3: Visual comparison with SOTAs on RealCE dataset.

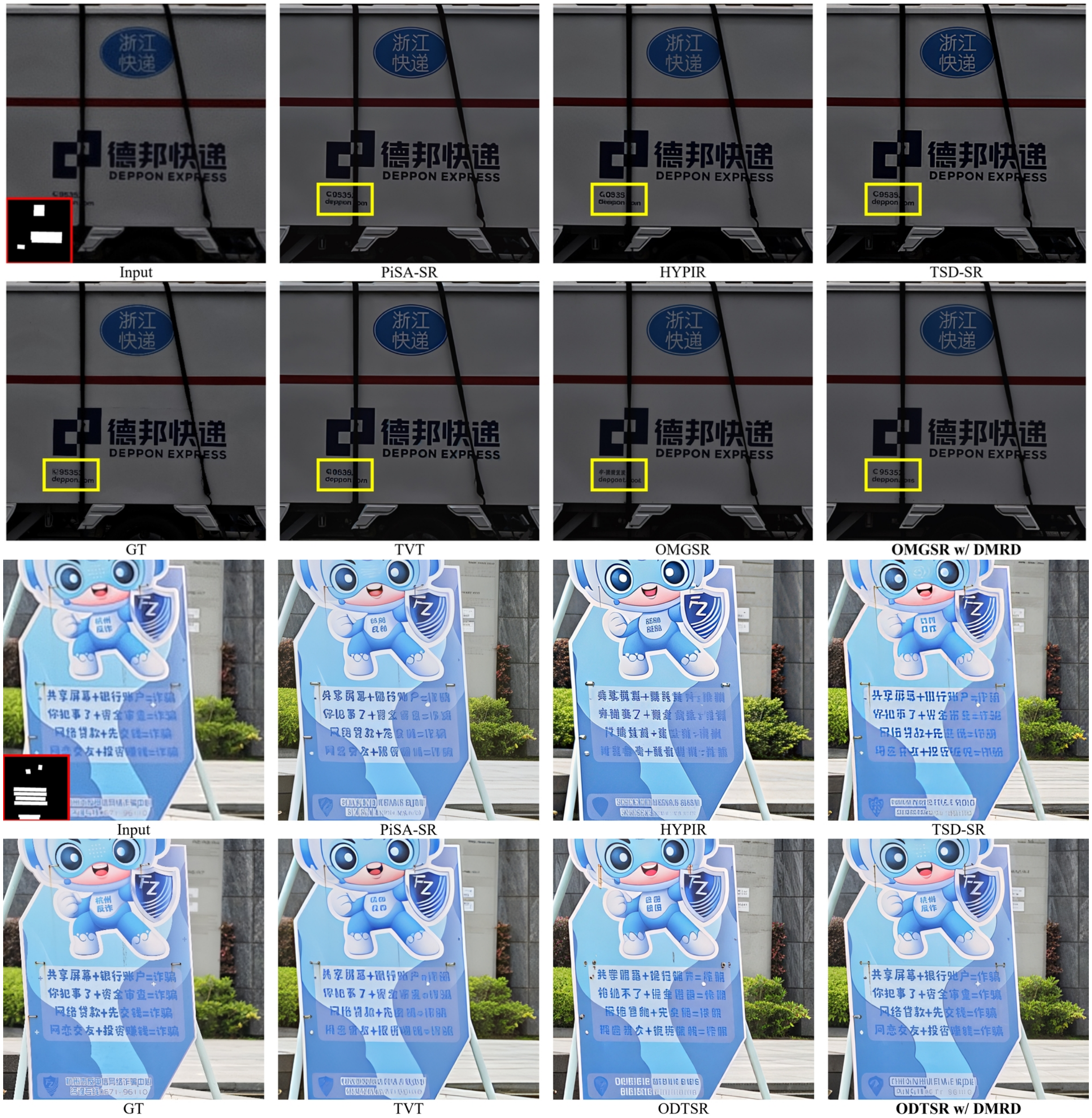


Figure 4: Visual comparison with SOTAs on UZ-ST dataset.

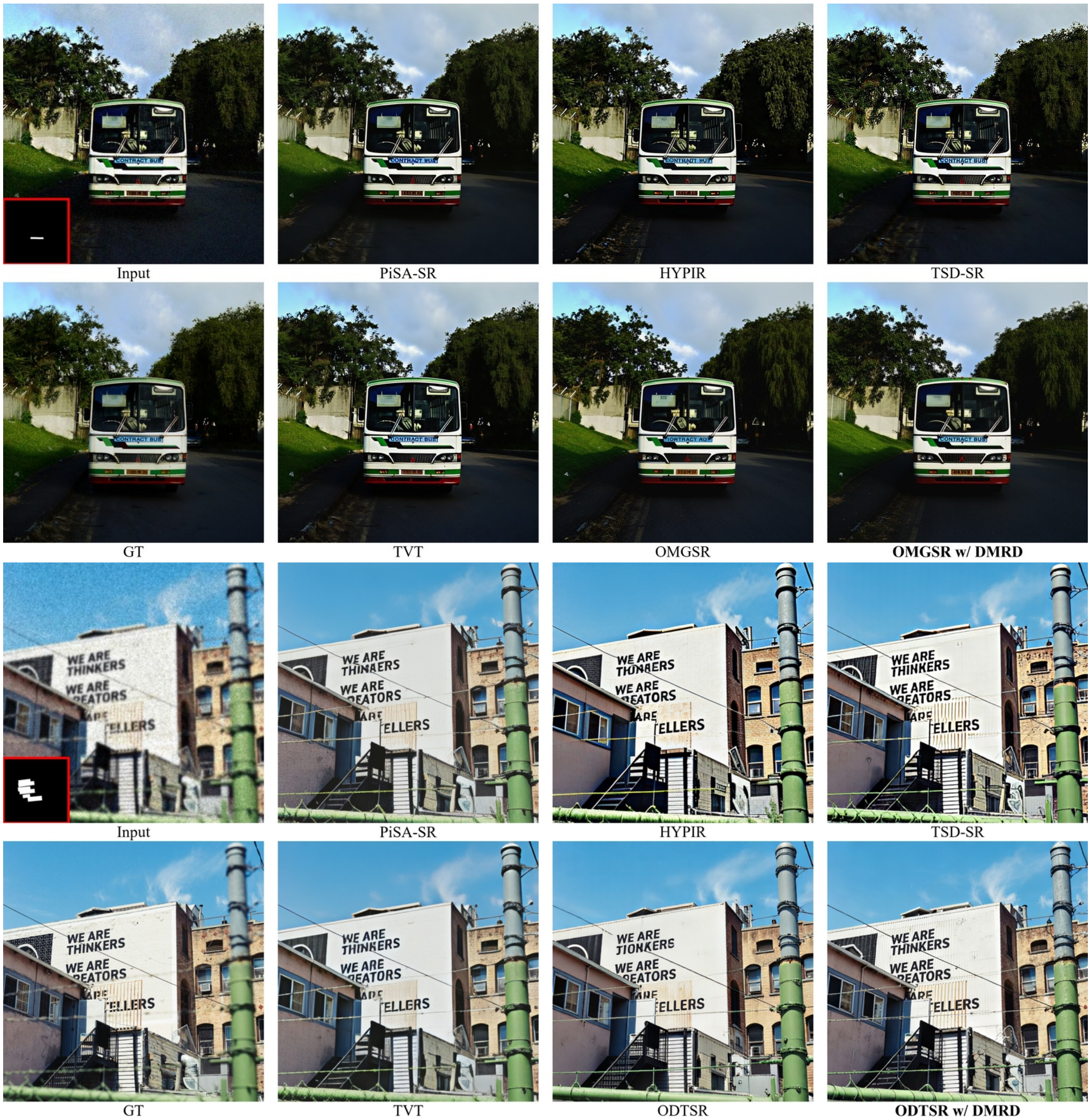


Figure 5: Visual comparison with SOTAs on WeTextEdit dataset.



\end{document}